\documentclass[10pt]{article}

\PassOptionsToPackage{table}{xcolor}
\usepackage{preprint}
\preprintrunning{Marlin: Recurrent KV Memory for Looped Language Models}
\usepackage{amsmath,amssymb,amsthm}
\usepackage{array}
\usepackage{booktabs}
\usepackage{graphicx}
\usepackage{xurl}
\usepackage{hyperref}
\usepackage{multirow}

\definecolor{linkblue}{rgb}{0.0,0.0,0.55}
\definecolor{rowtint}{HTML}{EEF3F8}
\hypersetup{
  colorlinks=true,
  linkcolor=linkblue,
  citecolor=linkblue,
  urlcolor=linkblue,
  pdftitle={Marlin: Recurrent KV Memory for Looped Language Models},
  pdfauthor={Konstantinos Sarantinos, Gregory Sarantinos},
  pdfsubject={},
  pdfkeywords={},
  pdfcreator={},
  pdfproducer={}
}

\newcommand{\R}{\mathbb{R}}
\newcommand{\Ein}{E_{\mathrm{in}}}
\newcommand{\Wout}{W_{\mathrm{out}}}
\newcommand{\Marlin}{Marlin}
\newcommand{\refmuted}[1]{\textcolor{black!58}{#1}}
\newcommand{\algline}[2]{\makebox[3.04in][l]{#1}\textcolor{black!55}{#2}}

\title{Marlin: Recurrent KV Memory for Looped Language Models}

\author{%
  {\bf Konstantinos Sarantinos \qquad Gregory Sarantinos}\\[4pt]
  Simeron Technologies\\[2pt]
  {\small\texttt{\{costas, gregory\}@simeron.ai}}%
}

\begin{document}
\maketitle

\begin{abstract}
Pretrained looped models reuse the same Transformer blocks across loops, yet they fail unseen two-hop prompts without chain-of-thought (CoT). We introduce \Marlin{}, a recurrent key-value (KV) memory without extra parameters whose two phases project the hidden states of the model onto a top-$k$ convex blend of input embeddings with root-mean-square scale matching and place those slots after the start token for later loops. On four open-weight looped models, brief fine-tuning lifts unseen two-hop accuracy above 95\% with almost complete causal bridge swaps. Raw hidden states in those same slots and DiscoLoop stay below 4\%. With bridge labels, detached discrete argmax in those slots matches soft projection because prefix KV slots and vocabulary projection handle supervised routing, while continuous differentiability lets the model discover bridges without labels under prompt dropout. Overwriting one fixed slot lets the model run 100 exact steps on memorized deterministic transitions. For unseen Wikipedia relations, \Marlin{} lifts composability over the base model (overlapping fine-tuned Native) and improves masked bridge swaps over Native at lower perplexity, though unmasked swaps lag DiscoLoop. Short prompts decode roughly twice as fast as minimal bridge CoT. Fixed slots still saturate on GSM8K and CRUXEval, and Phase~2 overfits on 60 low-resource Greek chains.
\end{abstract}

\section{Introduction}
\label{sec:intro}

Looped language models reuse shared Transformer blocks for test-time depth \citep{dehghani2019universal,geiping2025huginn,zhu2025ouro,fishman2026dory}. Trillion-token open-weight looped models such as Ouro, Huginn, and Dory reach strong accuracy per parameter with no long CoT traces \citep{wei2022cot}, because extra loops through the same blocks are meant to let the model compose separate facts inside its hidden states and skip explicit bridge tokens.

\begin{figure}[!t]
  \centering
  \includegraphics[width=\linewidth]{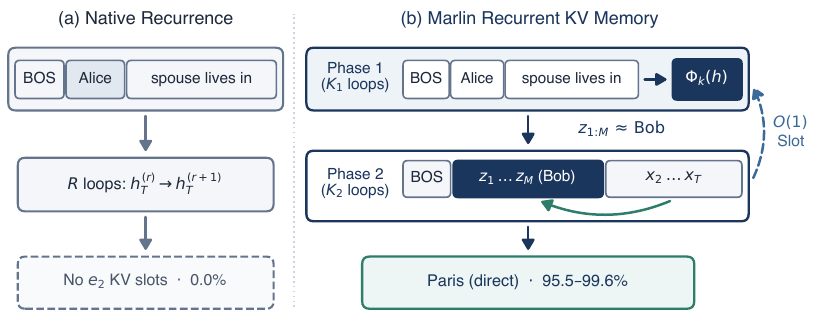}
  \caption{\textbf{Native recurrence versus \Marlin{} recurrent KV memory on a two-hop query.} (a) Standard recurrence feeds \smash{$h_T^{(r)}$} back into the final position while the prefix KV cache holds only \emph{Alice}, giving 0.0\% unseen two-hop accuracy. (b) \Marlin{} runs $K_1$ Phase-1 loops, projects intermediate states via $\Phi_k$ (Eqs.~\eqref{eq:topk_soft} and~\eqref{eq:remanifold}), and writes prefix KV slots $z_{1:M}$ (\emph{Bob}) after BOS for $K_2$ Phase-2 loops so prompt tokens attend to $z_{1:M}$ and emit \emph{Paris} directly. Dashed right arc marks $O(1)$ Fixed-Slot Overwrite.}
  \label{fig:arch}
\end{figure}

Extra loops do not compose facts automatically. Suppose a looped model already knows two separate facts, e.g., that \emph{Alice} is married to \emph{Bob} and that \emph{Bob} lives in \emph{Paris}. When we ask where \emph{Alice}'s spouse lives with no CoT trace, extra loops do not chain those facts. When \citet{chandradevan2026depth} evaluate pretrained Ouro and Huginn models on open Wikipedia fact pairs \citep{yang2024twohopfact} and disjoint synthetic chains \citep{balesni2024lessons}, extra loops help recall the separate facts, but latent composition stays flat and accuracy on unseen synthetic chains drops to zero even when linear probes recover \emph{Bob} in an intermediate loop. Later loops mostly sharpen token predictions \citep{zhu2026doloops} or rely on deeper KV states from earlier prompt tokens \citep{gong2026loopbehind}. Continuous hidden states also collapse over repeated loops \citep{alavi2026continuous}. Even with in-place token embedding projection via DiscoLoop \citep{fu2026discoloop}, pretrained looped models stay below 4\% on unseen two-hop chains after brief fine-tuning.

Why does a looped model that recovers \emph{Bob} in an intermediate loop fail to retrieve \emph{Paris} in a later loop? Standard recurrence hits two structural obstacles on a two-hop prompt. The hidden state leaving an intermediate loop aligns with the output unembedding head and not the input token embedding distribution and scale that early feed-forward layers use for subject lookup \citep{geva2023dissecting}. Two-hop retrieval also requires writing the bridge tokens into KV slots so later prompt tokens can attend to the bridge \citep{liang2026compute}. As Figure~\ref{fig:arch}(a) shows, updating the final hidden state in place cannot store a multi-token bridge in the KV cache and leaves only the prompt subject \emph{Alice} in the prefix KV cache.

We address both obstacles with \Marlin{}, a parameter-free recurrent KV memory that runs within at most the native loop budget by splitting the loops into two phases (Figure~\ref{fig:arch}(b)). In Phase~1, we run the first loops on the prompt to project the intermediate hidden state onto a sparse top-$k$ convex blend of rows from the input embedding table and rescale that projected state to match the input embedding RMS norm. In Phase~2, we place those projected slots right after the beginning-of-sequence (BOS) token so prompt tokens can attend to them and answer directly with no CoT. On deep deterministic chains, overwriting one fixed slot after BOS keeps prompt length constant at any depth.

On four open-weight looped models (Ouro-1.4B/2.6B, Huginn-3.5B under LoRA and full fine-tuning, and Dory1.0-4B), brief fine-tuning with \Marlin{} lifts unseen synthetic two-hop accuracy from 0\% to 95.5--99.6\% with matched causal bridge swaps and low bridge leakage. Ablations on Ouro-1.4B isolate where differentiability matters: detached discrete argmax matches soft projection once bridge labels are given, while gradients through $\Phi_k$ are needed for label-free discovery under prompt dropout. The remaining sections test the scope and limits of this design on 100-step Markovian walks, open-domain Wikipedia and Greek transfer, H100 latency against minimal bridge CoT, and variable-length math and code benchmarks.

\section{Method}
\label{sec:method}

A looped language model runs a shared stack of Transformer blocks $R$ times per token and keeps a separate KV cache at each loop $r \in \{1, \dots, R\}$. Let a pretrained looped model have vocabulary size $V$, hidden dimension $d$, input embedding matrix $\Ein \in \R^{V \times d}$, and output unembedding module $\Wout$. For a prompt $x_{1:T}$ with $x_1 = \mathrm{BOS}$, we write $\Ein(x_t) := (\Ein)_{x_t} \in \R^d$ for a single token lookup and $\Ein(x_{a:b}) \in \smash{\R^{(b-a+1) \times d}}$ for a token span. We write $\mathrm{Loop}_K(X) \in \R^{L \times d}$ for the hidden states after final normalization following $K$ recurrent loops over input matrix $X \in \R^{L \times d}$. In standard recurrence, all $R$ loops run over positions $1, \dots, T$, which creates the bottleneck in Figure~\ref{fig:arch}(a): at each loop $r$, hidden state $\smash{h_T^{(r)}}$ feeds directly into loop $r+1$ at position $T$, while prompt entity $e_1$ remains the only subject stored in the prefix KV cache.

Before writing the general update rules, we trace the \emph{Alice} $\to$ \emph{Bob} $\to$ \emph{Paris} prompt at $R = 4$ (Figure~\ref{fig:arch}(b)). In Phase~1, \Marlin{} runs $K_1 = 2$ loops on the prompt to predict the byte-pair encoding (BPE) tokens of the bridge \emph{Bob} at position $T$. We map those output logits into combinations of input token embeddings $z_{1:M}$ scaled to the input RMS norm and place the slots $z_{1:M}$ right after BOS. In Phase~2, the prompt tokens $x_{2:T}$ run through the remaining $K_2 = 2$ loops so that every prompt token attends causally to the prefix slots $z_{1:M}$ and the model outputs \emph{Paris} directly with no intermediate \emph{Bob} tokens.

\subsection{Vocabulary-Mediated Projection and Scale Matching}
\label{sec:remanifold}

To map a normalized hidden state $h \in \R^d$ from output logit space into a scaled combination of input token embeddings, we apply sparse top-$k$ soft decoding at temperature $\tau > 0$ with scalar RMS scale matching,
\begin{align}
\ell &= \Wout(h) \in \R^V, \qquad
\mathcal{I}_k = \mathrm{TopK}(\ell, k), \qquad
p_j = \frac{\exp(\ell_j / \tau)}{\sum_{j' \in \mathcal{I}_k} \exp(\ell_{j'} / \tau)} \quad (j \in \mathcal{I}_k),
\label{eq:topk_soft} \\
\bar{z} &= \underbrace{\sum_{j \in \mathcal{I}_k} p_j\, (\Ein)_{j}}_{\text{top-}k\text{ convex blend in }\Ein}, \qquad
\Phi_k(h) = \underbrace{\frac{\rho_{\mathrm{in}}}{\max(\mathrm{RMS}(\bar{z}),\, \epsilon)}}_{\text{row-RMS scale matching}}\,\bar{z},
\label{eq:remanifold}
\end{align}
where $\epsilon = 10^{-6}$, $\mathrm{RMS}(v) := \smash{\sqrt{\frac{1}{d}\|v\|_2^2}}$, and $\rho_{\mathrm{in}} := \mathrm{sg}\!\big(\smash{\frac{1}{V}\sum_{v=1}^V} \mathrm{RMS}((\Ein)_v)\big)$ is the detached mean row RMS of $\Ein$. The native $\Wout$ module of each model supports tied output heads on Huginn-3.5B and untied output heads on Ouro-1.4B, Ouro-2.6B, and Dory1.0-4B with Dory's learned vocabulary logit scaling \citep{loshchilov2024ngpt,fishman2026dory}.

The projection $\bar{z}$ lies in the convex hull of the top-$k$ input token embedding rows and need not coincide with a discrete token embedding. Diffuse softmax weights shrink the Euclidean norm of $\bar{z}$ relative to single token embedding rows, so multiplying by $\rho_{\mathrm{in}} / \mathrm{RMS}(\bar{z})$ restores the token embedding scale expected by early model layers. On normalized hypersphere models such as Dory1.0-4B, this scale matching maps $\bar{z}$ onto the unit hypersphere. The projection $\Phi_k$ adds no parameters and stays differentiable through $\ell_{\mathcal{I}_k}$. In Section~\ref{sec:ablations}, we also test a detached argmax baseline with $k = 1$ and no gradient through $\Phi_k$ to separate vocabulary projection from gradient flow through the slots.

\subsection{Two-Phase Recurrent Prefix KV Memory}
\label{sec:two_phase}

Real entities and non-Latin names often span multiple BPE tokens, e.g., 5--11 tokens for Greek names, which do not fit in one token slot. We therefore allocate $M$ recurrent memory slots in two phases that split core loops into $K_1$ loops for Phase~1 and $K_2$ loops for Phase~2. On Ouro models at $R = 4$, setting $K_1 = K_2 = 2$ matches native depth at 96 layers on Ouro-1.4B and 192 layers on Ouro-2.6B. On Huginn-3.5B at $R = 16$, setting $K_1 = K_2 = 8$ keeps all 64 core loop layers and runs the two prelude layers and two coda layers once per phase for 72 total layers compared to 68 native.

NVIDIA Dory1.0-4B pairs 8 input blocks with 20 shared recurrent blocks and 8 output Transformer blocks, which correspond to 16 input, 40 recurrent, and 16 output mixer sublayers. Native $R = 4$ runs 96 prefill blocks. Two phases with $K_1 = K_2 = 1$ run $36 + 36 = 72$ full prefill blocks and cut full prompt prefill blocks by 25\%. Even after counting the $M - 1 = 3$ incremental token steps of 36 blocks in Phase~1, total KV-cached token-layer FLOPs drop by 10.4\% at prompt length $T = 18$, although the model runs 180 sequential block passes before emitting the first answer token.

\begin{figure}[!t]
  \centering
  \begin{minipage}{\linewidth}
  \footnotesize
  \hrule height 0.9pt\vspace{2pt}
  \textbf{Algorithm 1:} PyTorch forward pass for Two-Phase \Marlin{} (prefix virtual KV slots) and $O(1)$ Fixed-Slot Overwrite.
  \vspace{1.5pt}\hrule height 0.5pt\vspace{2pt}
  {\ttfamily\fontsize{7.7pt}{8.8pt}\selectfont
  \noindent\textbf{def} phi\_k(h, W\_out, E\_in, k=128, tau=1.0, hard=False):\\
  \algline{\hspace*{0.9em}logits = W\_out(h)}{\# [B, V] native unembedding}\\
  \algline{\hspace*{0.9em}\textbf{if} hard:}{\# k=1 detached control (Sec. 4.2)}\\
  \hspace*{1.8em}z\_bar = E\_in[logits.argmax(-1)].detach()\\
  \hspace*{0.9em}\textbf{else}:\\
  \hspace*{1.8em}vals, idx = logits.topk(k, dim=-1)\\
  \hspace*{1.8em}z\_bar = (softmax(vals / tau, dim=-1).unsqueeze(-1) * E\_in[idx]).sum(-2)\\
  \hspace*{0.9em}rho\_in = E\_in.detach().pow(2).mean(-1).clamp\_min(1e-12).sqrt().mean()\\
  \hspace*{0.9em}\textbf{return} z\_bar * (rho\_in / z\_bar.pow(2).mean(-1, keepdim=True).clamp\_min(1e-12).sqrt())\\[3pt]
  \noindent\textbf{def} marlin\_forward(x\_ids, K1, K2, M, W\_out, E\_in, H=2, fixed\_slot=False, hard=False):\\
  \algline{\hspace*{0.9em}X = E\_in[x\_ids]}{\# [B, T, d], x\_ids[:, 0] = BOS}\\
  \algline{\hspace*{0.9em}\textbf{if} fixed\_slot:}{\# O(1)-memory Markovian overwrite}\\
  \hspace*{1.8em}X\_cur = X\\
  \hspace*{1.8em}\textbf{for} \_ \textbf{in} range(H - 1):\\
  \hspace*{2.7em}z = phi\_k(Loop(X\_cur, K1)[:, -1], W\_out, E\_in, hard=hard)\\
  \algline{\hspace*{2.7em}X\_cur = cat([X[:, :1], z.unsqueeze(1), X[:, 1:]], dim=1)}{\# constant length T+1}\\
  \hspace*{1.8em}\textbf{return} W\_out(Loop(X\_cur, K2)[:, -1])\\
  \hspace*{0.9em}h, kv = Loop\_kv(X, K1)\\
  \hspace*{0.9em}z = [phi\_k(h[:, -1], W\_out, E\_in, hard=hard)]\\
  \algline{\hspace*{0.9em}\textbf{for} \_ \textbf{in} range(1, M):}{\# incremental Phase-1 slots}\\
  \hspace*{1.8em}h, kv = Loop\_kv(z[-1].unsqueeze(1), K1, kv=kv)\\
  \hspace*{1.8em}z.append(phi\_k(h[:, -1], W\_out, E\_in, hard=hard))\\
  \algline{\hspace*{0.9em}X2 = cat([X[:, :1], stack(z, dim=1), X[:, 1:]], dim=1)}{\# [BOS, z\_\{1:M\}, x\_\{2:T\}]}\\
  \algline{\hspace*{0.9em}\textbf{return} W\_out(Loop(X2, K2)[:, -1])}{\# direct answer (no CoT)}
  }
  \vspace{2pt}\hrule height 0.9pt
  \end{minipage}
\end{figure}

Algorithm~1 lists the forward pass for both prefix memory slots and Fixed-Slot Overwrite. In Phase~1, we run $K_1$ loops over prompt embeddings $X = \Ein(x_{1:T})$ with a differentiable loop KV cache to form the first slot $z_1 = \Phi_k(\smash{h^{(K_1)}_T})$ via Eqs.~\eqref{eq:topk_soft} and~\eqref{eq:remanifold} before appending each previous slot $z_{m-1}$ for $m = 2, \dots, M$ and running one incremental cached step through $K_1$ loops to form slot $z_m = \Phi_k(\smash{h^{(K_1)}_{T+m-1}})$.

Phase~2 places the slots $z_{1:M}$ right after the BOS token along the sequence dimension,
\begin{equation}
  \tilde{X}^{(2)} = \big[\,\Ein(x_1),\; z_1, \dots, z_M,\; \Ein(x_2), \dots, \Ein(x_T)\,\big] \in \R^{(T+M) \times d}.
  \label{eq:virtual_prefix}
\end{equation}
We then run $K_2$ loops over \smash{$\tilde{X}^{(2)}$} and decode $e_3$ directly from the final position with no CoT output. In this prefix layout, every prompt token in $x_{2:T}$ attends causally to the bridge at every Phase-2 layer \citep{liang2026compute,geva2023dissecting}. In Sections~\ref{sec:ablations} and~\ref{sec:latency}, we also test raw hidden state slots and suffix placement (\Marlin{}-Suffix), which appends $z_{1:M}$ after $x_T$ so Phase~2 can reuse the Phase-1 prompt KV cache and skip a second prompt prefill.

\subsection{Training Objectives}
\label{sec:objectives}

When Phase~2 still sees the prompt tokens $x_{2:T}$, training with final answer cross-entropy (CE) alone hits a \emph{cold-start} symmetry trap. Since the slots $z_{1:M}$ carry no bridge signal at initialization, Phase~2 relies heavily on the visible prompt tokens and leaves Phase-1 routing partial (or collapsed under a learned gate, Section~\ref{sec:ablations}) unless training either supervises the slots directly or restricts direct access to the prompt tokens.

Our default supervised objective pairs the final answer language modeling loss with an intermediate auxiliary CE loss on compositional training items,
\begin{equation}
  \mathcal{L} = \mathcal{L}_{\mathrm{LM}} + \lambda_{\mathrm{aux}}\,\mathcal{L}_{\mathrm{aux}}.
  \label{eq:loss}
\end{equation}
Here $\mathcal{L}_{\mathrm{aux}}$ supervises the $M$ Phase-1 slot logits against the BPE tokens of training bridge $e_2$ padded with EOS. Any bridge longer than $M$ tokens is truncated to its first $M$ tokens. When answer $e_3$ spans multiple tokens, we teacher-force the answer tokens directly after the prompt in Phase~2. Training prompts outside composition, e.g., atomic facts or explicit CoT, pass through the active model with $\lambda_{\mathrm{aux}} = 0$, while WikiText-2 replay uses standard recurrence at $R = 4$. Native and DiscoLoop baselines receive matched first-token auxiliary supervision at loop $K_1$ to match one slot of \Marlin{}. Raw hidden state baselines with four slots receive the same auxiliary supervision over all four slots.

We also train a label-free single-slot model ($M = 1$, $\lambda_{\mathrm{aux}} = 0$, labeled Zero-Aux in Section~\ref{sec:ablations}) to test if continuous differentiability through $\Phi_k$ can discover bridge routing on its own. For each training prompt, we sample one binary mask over interior prompt tokens $x_{2:T-1}$ with probability $p_{\mathrm{drop}}$ at each token and apply a $-10^4$ additive attention key bias shared over all Phase-2 layers and attention heads in every loop at every query position and at teacher-forced answer tokens. Native and DiscoLoop baselines get the identical mask per prompt during loops $K_1+1, \dots, R$. This prompt dropout needs no span labels, i.e., masking random interior prompt tokens stops Phase~2 from reliably reading $e_1$ again and pushes Phase~1 to write $e_2$ into the slot using final answer CE alone.

\subsection{\texorpdfstring{$O(1)$}{O(1)}-Memory Fixed-Slot Overwrite for Markovian Chains}
\label{sec:fixedslot}

Appending one new prefix slot per hop grows sequence length linearly with depth and pushes deep walks into unseen positional offsets. For Markovian chains $e_0 \to e_1 \to \dots \to e_H$ where the next node depends only on the current state and fits in one token, we maintain one fixed slot $\smash{z^{(s)}} \in \R^d$ at position 2 directly after $x_1 = \mathrm{BOS}$ in 1-based indexing. We omit the slot on step $s = 1$ and overwrite it in place on each later step $s = 2, \dots, H-1$,
\begin{align}
  X^{(1)} &= \Ein(x_{1:T}) \in \R^{T \times d}, \qquad
  X^{(s)} = \big[\Ein(x_1),\, z^{(s-1)},\, \Ein(x_{2:T})\big] \in \R^{(T+1) \times d}\;(s \ge 2),
  \label{eq:fixed_slot_seq} \\
  h^{(s)} &= \big(\mathrm{Loop}_{K_1}(X^{(s)})\big)_{L_s}, \qquad
  z^{(s)} = \Phi_k(h^{(s)}) \quad (s = 1, \dots, H-1),
  \label{eq:fixed_slot}
\end{align}
where $L_1 = T$ and $L_s = T+1$ for $s \ge 2$. A final pass of $K_2$ loops reads $e_H$ from the last position of $\mathrm{Loop}_{K_2}(\smash{X^{(H)}})$ via $\Wout$ after $R = K_1(H-1) + K_2 = 2H$ total loops for $K_1 = K_2 = 2$. Sequence length stays fixed at $T+1$. Every step stays inside the positional layout and 1-based pretrained loop indices $r \in \{1, 2\}$ seen in short-chain training.

Eq.~\eqref{eq:fixed_slot} overwrites slot $\smash{z^{(s-1)}}$ in place and targets Markovian chains with single-token nodes, homogeneous transitions, prompts without horizon $H$, and an external horizon $H$. During training on $H \in \{2, 3\}$, gradients flow through $\smash{z^{(s-1)}} \to \smash{X^{(s)}} \to \smash{z^{(s)}}$ without detachment, averaging auxiliary CE over steps $s = 1, \dots, H-1$ against target nodes $e_s$. Native and DiscoLoop baselines receive matched auxiliary supervision at loop $2s$, with atomic single-hop edges trained in two loops at $\lambda_{\mathrm{aux}} = 0$. Branching chains or tasks that track multiple states at once need a growing prefix slot memory, not a single overwritten slot. Under Fixed-Slot Overwrite, KV cache memory stays $O(1)$ in horizon $H$ and loop compute scales linearly with horizon $H$.

\section{Experimental Setup}
\label{sec:setup}

Every benchmark splits training and test prompts by entity or relation. We give every baseline matched intermediate supervision and test slot usage with causal bridge swaps whenever possible.\footnote{Complete optimization schedules with GPU hardware and software versions appear in Appendix~\ref{app:hparams}. Source code and reproduction scripts are hosted at \url{https://github.com/simeronAI/marlin}.}

\paragraph{Models and Optimization.}
We test four open-weight looped models from three organizations: untied ByteDance Ouro-1.4B and Ouro-2.6B at $R = 4$ loops \citep{zhu2025ouro}, tied UMD Huginn-3.5B with a 2-layer prelude and 2-layer coda around a 4-layer core at $R = 16$ \citep{geiping2025huginn}, and untied NVIDIA Dory1.0-4B with normalized hypersphere layers and interleaved sliding window attention \citep{fishman2026dory}. Qwen3-1.7B and Qwen3-4B serve as dense baselines \citep{qwen2025qwen3}. Default \Marlin{} training sets $k = 128$ and $\tau = 1.0$, with $\lambda_{\mathrm{aux}} = 0.5$ in supervised training or $\lambda_{\mathrm{aux}} = 0$ without auxiliary bridge labels, setting $p_{\mathrm{drop}} = 0.5$ when prompt dropout is active. Full model training uses FP32 master weights under mixed precision autocast in BF16 on Ampere or Hopper GPUs and FP16 on V100S with 8-bit paged AdamW \citep{loshchilov2019adamw} at weight decay $0.01$, gradient clip $1.0$, linear warmup, and cosine decay to 10\% of the peak learning rate. On Huginn-3.5B we also test rank-64 LoRA adapters ($\alpha = 128$) \citep{hu2022lora} over frozen BF16 weights with FP32 adapters. Our Dory1.0-4B wrapper matches native HuggingFace forward passes at 0.0 maximum absolute error over 2D and 4D attention masks.

\paragraph{Synthetic Composition and Multi-Hop Iteration.}
For synthetic composition, we use the official Balesni synthetic-spouses all split with 243 unseen test chains and no entity overlap in $e_1, e_2, e_3$ \citep{balesni2024lessons,chandradevan2026depth}. We measure strict accuracy for emitting $e_3$ with zero leakage of bridge $e_2$, split by single-token versus multi-token bridges. We also record Phase-1 bridge exact match (EM), CoT accuracy, and causal bridge swaps on 100 unseen test pairs. Each swap copies the Phase-1 state from prompt $B$ into prompt $A$, replacing \smash{$z_{1:M}^{(A)}$} with \smash{$z_{1:M}^{(B)}$} for \Marlin{} and copying \smash{$h_T^{(K_1)}$} at the final token position of loop $K_1$ for Native and DiscoLoop baselines. To test slot routing directly, we mask \smash{$e_1^{(A)}$} in Phase~2 via an additive attention bias on Ouro and Dory models or by setting the input embeddings of \smash{$e_1^{(A)}$} to 0 on Huginn to compare answer flips to \smash{$e_3^{(B)}$} against an unswapped masked baseline. Huginn requires input masking, as its fused SDPA lacks arbitrary 4D key bias. For depth extrapolation, we train Ouro-1.4B on short Graph~A chains ($H \le 3$) mixed with atomic edges from Graph~A and disjoint Graph~B. We then test unseen Graph~B chains on 150 growing-slot walks and 100 Fixed-Slot Overwrite starts over 10 disjoint 105-cycles.

\paragraph{Open-Domain Facts, Reasoning Boundaries, and Latency.}
For Wikipedia composition, we split TwoHopFact into 26 training and 26 unseen test relation types ($n = 1{,}200$) \citep{yang2024twohopfact} and test SOCRATES ($n = 1{,}200$) without task fine-tuning \citep{yang2024socrates}. We measure raw 2-hop EM and conditioned composability $C(R) := P(\text{2-hop EM} \mid \text{hop-1 EM} \land \text{hop-2 EM})$. We also run real-entity causal swaps on test pairs sharing relation $r_2$ where both hops are known and $e_2, e_3$ differ. We measure standard 4-loop language model quality by WikiText-2 perplexity over the first 8,192 test tokens \citep{merity2017wikitext} and ARC-Easy / ARC-Challenge on 200 test items each \citep{clark2018arc}. We also run a small Greek test on Ouro-1.4B with 60 training chains and 40 test chains over disjoint entities, where UTF-8 bridge names span 5--11 BPE tokens and use $M = 10$ memory slots.

To test fixed-slot ceilings, we run GSM8K on 1,319 test problems \citep{cobbe2021gsm8k} and CRUXEval on 200 test and 600 training Python functions \citep{gu2024cruxeval}. On GSM8K, we compare single-phase silent \Marlin{} at $M = 16$ on Ouro-1.4B against the pretrained base model, fine-tuned Native No-CoT, and native explicit CoT. We supervise the slots with calculator steps truncated to 16 tokens and give Native No-CoT matched loop-2 first-token supervision. On CRUXEval, we compare two-phase silent \Marlin{} with $2 \times 12$ slots on Ouro-1.4B and Ouro-2.6B, along with a $2 \times 10$ slot model on Ouro-1.4B whose traces are filtered to mutated variables, against the base model, DiscoLoop, Native No-CoT, and explicit trace CoT.

All Ouro-1.4B and Ouro-2.6B latency numbers come from one unified NVIDIA H100 PCIe session using BF16 eager SDPA with KV caching and CUDA synchronization on short Balesni prompts for 48 queries at $bs = 1$ and 64 queries at $bs = 16$. That latency session times 3-token Native No-CoT, 7-token minimal bridge CoT, and 24-token full CoT against \Marlin{}-Prefix and \Marlin{}-Suffix with KV reuse at $M \in \{1, 4\}$. We sweep prompt lengths $T \in \{32, 256, 1024, 2048\}$ at $bs \in \{1, 8\}$. Separate NVIDIA H200 runs time Dory1.0-4B with HuggingFace \texttt{generate}. Individual test predictions were not saved for the primary suite, so we report exact two-sided Fisher tests and compile 95\% Wilson confidence intervals in Appendix~\ref{app:stats}.\footnote{Unpaired Fisher tests are conservative versus paired McNemar tests (needing per-item logs) on shared fixed denominators, while $C(R)$ compares each model's own both-known subset instead of a common-support intersection and is subject to hop-1 selection effects (Appendix~\ref{app:stats}).}

\section{Results}
\label{sec:results}

\subsection{Two-Hop Composition on Four Looped Architectures}
\label{sec:main_results}

Every fine-tuned model memorizes all held-out synthetic facts (Table~\ref{tab:main_4arch}). Even when we add matched mid-loop supervision to the native looped baselines, which brings their Phase-1 bridge recall above 86\% on Ouro and Dory, the native baselines stay at 0.0\% strict accuracy on unseen two-hop queries with zero swap flips, as later loops cannot read that bridge state in place. On Ouro, adding the DiscoLoop gate \citep{fu2026discoloop} for one epoch leaves strict accuracy below 4\% on both scales. DiscoLoop is designed for pretraining from scratch, not brief fine-tuning.

\begin{table}[!t]
  \centering
  \caption{\textbf{Zero-leakage synthetic two-hop composition across four open looped models ($n=243$, zero entity overlap).} All fine-tuned models reach 100.0\% held-out atomic recall under matched mid-pass supervision. Layers/Fwd counts full-sequence prefill blocks (Dory1.0-4B runs 72 vs.\ 96 blocks, cutting prefill blocks by 25\% and KV-cached token-layer FLOPs at $T=18$ by 10.4\%, while Huginn runs 72 vs.\ 68 with two prelude/coda passes). Multi-token counts depend on the tokenizer ($n_{\mathrm{multi}} \in \{30, 38, 19\}$ for Ouro, Huginn, Dory). Swap gives $e_1$-masked flips to \smash{$e_3^{(B)}$} on 100 pairs (0.0\% no-swap control). Best comparable metric per block in \textbf{bold}.}
  \label{tab:main_4arch}
  \scriptsize
  \renewcommand{\arraystretch}{0.93}
  \setlength{\tabcolsep}{1.8pt}
  \begin{tabular}{>{\raggedright\arraybackslash}p{1.05in}lcr@{\hspace{3pt}}rrrrrrr}
    \toprule
    \textbf{Model (Lab / Arch.)} & \textbf{Method} & \textbf{Mode} & \textbf{Extra} & \textbf{Layers} & \textbf{Strict} & \textbf{1-tok /} & \textbf{Leak\,$\downarrow$} & \textbf{P1 $e_2$} & \textbf{CoT} & \textbf{Swap} \\
     & & & \textbf{Params} & \textbf{/ Fwd} & \textbf{All (\%)} & \textbf{Multi (\%)} & \textbf{(\%)} & \textbf{EM (\%)} & \textbf{(\%)} & \textbf{Flip (\%)} \\
    \midrule
    \refmuted{Qwen3-1.7B (Alibaba, Dense)} & \refmuted{Dense 1-Pass} & \refmuted{Full} & \refmuted{0} & \refmuted{28} & \refmuted{0.0} & \refmuted{0.0 / 0.0} & \refmuted{12.3} & \refmuted{0.0} & \refmuted{61.7} & \refmuted{---} \\
    \midrule
    \multirow{3}{1.05in}{\raggedright Ouro-1.4B (ByteDance, 24L untied)} & Native + Aux & Full & 0 & 96 & 0.0 & 0.0 / 0.0 & 53.9 & 86.4\rlap{$^*$} & 66.7 & 0.0 \\
     & DiscoLoop + Aux & Full & 2,049 & 96 & 1.7 & 1.9 / 0.0 & 51.0 & 78.6\rlap{$^*$} & 20.6 & 3.0 \\
     & \cellcolor{rowtint}\textbf{\Marlin{} ($M=4$)} & \cellcolor{rowtint}Full & \cellcolor{rowtint}0 & \cellcolor{rowtint}96 & \cellcolor{rowtint}\textbf{98.8}\rlap{$^\S$} & \cellcolor{rowtint}\textbf{99.1 / 96.7} & \cellcolor{rowtint}\textbf{0.4} & \cellcolor{rowtint}\textbf{99.6} & \cellcolor{rowtint}\textbf{97.5} & \cellcolor{rowtint}\textbf{98.0} \\
    \midrule
    \multirow{3}{1.05in}{\raggedright Ouro-2.6B (ByteDance, 48L untied)} & Native + Aux & Full & 0 & 192 & 0.0 & 0.0 / 0.0 & 64.6 & 86.4\rlap{$^*$} & 57.6 & 0.0 \\
     & DiscoLoop + Aux & Full & 2,049 & 192 & 3.7 & 3.8 / 3.3 & 65.0 & 73.3\rlap{$^*$} & 30.0 & 4.0 \\
     & \cellcolor{rowtint}\textbf{\Marlin{} ($M=4$)} & \cellcolor{rowtint}Full & \cellcolor{rowtint}0 & \cellcolor{rowtint}192 & \cellcolor{rowtint}\textbf{99.6} & \cellcolor{rowtint}\textbf{99.5 / 100.0} & \cellcolor{rowtint}\textbf{0.4} & \cellcolor{rowtint}\textbf{100.0} & \cellcolor{rowtint}\textbf{100.0} & \cellcolor{rowtint}\textbf{100.0} \\
    \midrule
    \multirow{4}{1.05in}{\raggedright Huginn-3.5B (UMD, $R=16$ tied)} & Native + Aux & LoRA & 0 & 68 & 0.0 & 0.0 / 0.0 & 15.2 & 41.2\rlap{$^*$} & 79.8 & ---$^\ddagger$ \\
     & \cellcolor{rowtint}\textbf{\Marlin{} ($M=4$)} & \cellcolor{rowtint}LoRA & \cellcolor{rowtint}0 & \cellcolor{rowtint}72 & \cellcolor{rowtint}\textbf{99.2} & \cellcolor{rowtint}\textbf{99.5 / 97.4} & \cellcolor{rowtint}\textbf{0.4} & \cellcolor{rowtint}\textbf{99.6} & \cellcolor{rowtint}\textbf{95.9} & \cellcolor{rowtint}\textbf{99.0} \\
     & Native + Aux & Full & 0 & 68 & 0.0 & 0.0 / 0.0 & 16.9 & 38.3\rlap{$^*$} & 77.0 & ---$^\ddagger$ \\
     & \cellcolor{rowtint}\textbf{\Marlin{} ($M=4$)} & \cellcolor{rowtint}Full & \cellcolor{rowtint}0 & \cellcolor{rowtint}72 & \cellcolor{rowtint}\textbf{95.5} & \cellcolor{rowtint}\textbf{96.1 / 92.1} & \cellcolor{rowtint}\textbf{0.4} & \cellcolor{rowtint}\textbf{99.6} & \cellcolor{rowtint}\textbf{96.3} & \cellcolor{rowtint}\textbf{96.0} \\
    \midrule
    \multirow{2}{1.05in}{\raggedright Dory1.0-4B (NVIDIA, nGPT untied)} & Native + Aux ($R=4$) & Full & 0 & 96 & 0.0 & 0.0 / 0.0 & 22.6 & 90.9\rlap{$^*$} & 79.8 & 0.0 \\
     & \cellcolor{rowtint}\textbf{\Marlin{} ($M=4$, $1{+}1$)} & \cellcolor{rowtint}Full & \cellcolor{rowtint}0 & \cellcolor{rowtint}72 & \cellcolor{rowtint}\textbf{98.4} & \cellcolor{rowtint}\textbf{98.7 / 94.7} & \cellcolor{rowtint}\textbf{0.0} & \cellcolor{rowtint}\textbf{99.2} & \cellcolor{rowtint}\textbf{99.2} & \cellcolor{rowtint}\textbf{99.0} \\
    \bottomrule
  \end{tabular}
  \vspace{-2pt}
  \begin{flushleft}\scriptsize $^*$Single-token readout scored against full bridge string (capped at single-token share: 87.7\% Ouro, 84.4\% Huginn, 92.2\% Dory). $^\ddagger$Huginn Native swaps were not executed (0.0\% baseline accuracy), and Huginn \Marlin{} swaps zero $e_1$ embeddings. $^\S$Three Ouro-1.4B seeds average $99.0\% \pm 0.9\%$ strict ($98.8\%, 100.0\%, 98.4\%$), $97.8\% \pm 1.9\%$ multi-token, $99.0\% \pm 1.0\%$ masked swap, and $98.7\% \pm 1.5\%$ unmasked swap. Unmasked \Marlin{} swaps across the five rows are 97.0\%, 100.0\%, 99.0\%, 96.0\%, and 99.0\% (0.0\% Native, 2.0--4.0\% DiscoLoop).\end{flushleft}
\end{table}

\begin{figure}[!b]
  \centering
  \includegraphics[width=\linewidth]{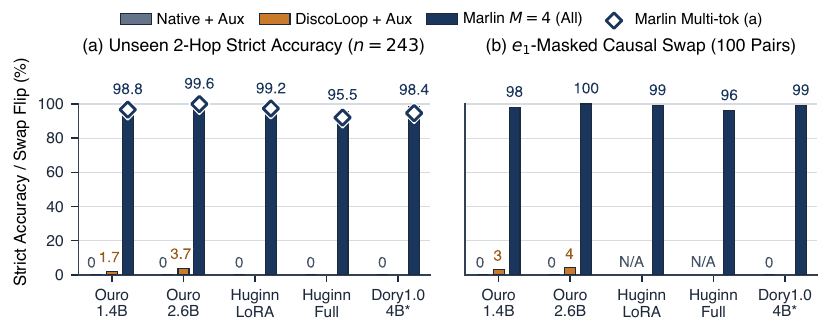}
  \caption{\textbf{Cross-architecture results across ByteDance, UMD, and NVIDIA looped models.} (a) Strict zero-leakage two-hop accuracy ($n=243$), comparing Native and DiscoLoop against \Marlin{} overall bars and multi-token bridge diamond markers (92.1--100.0\%). Asterisk marks Dory1.0-4B \Marlin{} ($1{+}1$), using 25\% fewer full-sequence prefill blocks than native $R=4$. (b) $e_1$-masked causal bridge-swap flip rates on 100 pairs (0.0\% no-swap control across all executed rows, with unexecuted Huginn Native rows marked N/A).}
  \label{fig:4arch}
\end{figure}

Figure~\ref{fig:4arch}(a) compares unseen two-hop accuracy and multi-token bridge accuracy on all four open looped models. We find that \Marlin{} lifts strict accuracy to 95.5--99.6\% ($p < 10^{-100}$ against every native baseline). The same gain holds on untied Ouro, on tied Huginn-3.5B under both LoRA and full fine-tuning, and on normalized Dory1.0-4B. Four slots hold bridge names split into multiple BPE tokens (e.g., multi-word names) so the multi-token bridge markers in Figure~\ref{fig:4arch}(a) follow the overall accuracy bars closely. On tied Huginn-3.5B, we observe that LoRA stays slightly ahead of full fine-tuning (Table~\ref{tab:main_4arch}), which we hypothesize reflects smaller weight drift in the shared recurrent block during short fine-tuning. On Dory1.0-4B, running two phases of one loop each cuts the prefill blocks by 25\%. When the three Phase-1 slot steps are counted, total KV-cached token-layer FLOPs at $T = 18$ still drop by 10.4\%.

Three Ouro-1.4B seeds confirm low run variance. Bridge leakage stays below half a percent in every \Marlin{} model (Table~\ref{tab:main_4arch}). In Figure~\ref{fig:4arch}(b), masking the prompt subject and swapping the Phase-1 memory slots flips the model answer to the donor answer on nearly every prompt pair, with 0.0\% false flips on unswapped masked prompts and matching flip rates under unmasked swaps (Table~\ref{tab:main_4arch}). Phase~2 reads the bridge slots from memory and does not rely on a static prompt prefix \citep{zheng2026continuity}.

\subsection{Ablation of Projection, Slots, and Supervision}
\label{sec:ablations}

\begin{figure}[!b]
  \centering
  \includegraphics[width=\linewidth]{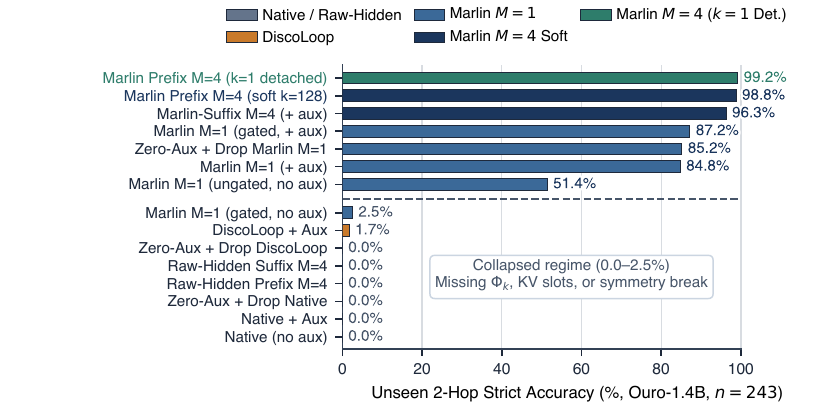}
  \caption{\textbf{Mechanistic ablation ladder on Ouro-1.4B (Balesni $n=243$, $R=4$).} Variants lacking vocabulary-space projection, dedicated KV slots, or symmetry breaking stay in the collapsed 0.0--2.5\% regime. Under auxiliary bridge supervision, detached discrete argmax ($k=1$, 99.2\%) matches soft $\Phi_k$ (98.8\%), whereas continuous differentiability enables label-free zero-aux discovery under prompt-key dropout (85.2\%).}
  \label{fig:ablation}
\end{figure}

To separate vocabulary projection, dedicated KV slots, and gradient flow through $\Phi_k$, we run an ablation ladder on Ouro-1.4B at fixed depth $R = 4$ (Table~\ref{tab:ablations}, Figure~\ref{fig:ablation}).

\begin{table}[!t]
  \centering
  \caption{\textbf{Mechanistic and supervision ablation ladder on Ouro-1.4B (Balesni $n=243$, $R=4$).} All rows use full fine-tuning at batch size 64. $^\star$Epoch-1 checkpoints from an earlier 2-epoch cosine run, $^*$single-token loop-2 readout (87.7\% cap), $^\dagger$first-token loop-2 probe (unbolded, not comparable to full multi-token EM), and gated rows add 4,098 parameters. Soft $k=128$ and detached $k=1$ Prefix $M=4$ are statistically indistinguishable ($p=1.000$).}
  \label{tab:ablations}
  \resizebox{\textwidth}{!}{%
  \scriptsize%
  \renewcommand{\arraystretch}{0.92}%
  \setlength{\tabcolsep}{4.0pt}%
  \begin{tabular}{lr@{\hspace{8pt}}crrrrr}
    \toprule
    \textbf{Variant (Ouro-1.4B, $R=4$)} & \textbf{Extra} & \textbf{Aux /} & \textbf{Strict} & \textbf{1-tok /} & \textbf{Leak\,$\downarrow$} & \textbf{P1 $e_2$} & \textbf{Swap} \\
     & \textbf{Params} & \textbf{Drop} & \textbf{All (\%)} & \textbf{Multi (\%)} & \textbf{(\%)} & \textbf{EM (\%)} & \textbf{Flip (\%)} \\
    \midrule
    Native (no aux, per-loop CE)\rlap{$^\star$} & 0 & No / No & 0.0 & --- & 25.9 & 23.9\rlap{$^\dagger$} & 0.0 \\
    Native + Aux & 0 & Yes / No & 0.0 & 0.0 / 0.0 & 53.9 & 86.4\rlap{$^*$} & 0.0 \\
    DiscoLoop + Aux & 2,049 & Yes / No & 1.7 & 1.9 / 0.0 & 51.0 & 78.6\rlap{$^*$} & 3.0 \\
    \Marlin{} $M=1$ (gated, no aux/drop)\rlap{$^\star$} & 4,098 & No / No & 2.5 & --- & 56.0 & 64.2\rlap{$^\dagger$} & 13.0 \\
    \midrule
    Zero-Aux + Drop Native & 0 & No / 0.5 & 0.0 & 0.0 / 0.0 & 40.7 & 1.2\rlap{$^*$} & 0.0 \\
    Zero-Aux + Drop DiscoLoop & 2,049 & No / 0.5 & 0.0 & 0.0 / 0.0 & 65.4 & 0.0\rlap{$^*$} & 0.0 \\
    \Marlin{} $M=1$ (ungated, no aux/drop) & 0 & No / No & 51.4 & 58.7 / 0.0 & 29.2 & 83.5 & 65.0 \\
    Zero-Aux + Drop \Marlin{} $M=1$ & 0 & No / 0.5 & 85.2 & 94.8 / 16.7 & 1.2 & 87.7 & 85.0 \\
    \midrule
    Raw-Hidden Prefix $M=4$ (Coconut-style) & 0 & Yes / No & 0.0 & 0.0 / 0.0 & 54.7 & 88.5 & 0.0 \\
    Raw-Hidden Suffix $M=4$ (Coconut-style) & 0 & Yes / No & 0.0 & 0.0 / 0.0 & 39.9 & 88.9 & 0.0 \\
    \midrule
    \Marlin{} $M=1$ & 0 & Yes / No & 84.8 & 95.3 / 10.0 & 0.8 & 87.7 & 81.0 \\
    \Marlin{} $M=1$ (gated)\rlap{$^\star$} & 4,098 & Yes / No & 87.2 & --- & 1.2 & 100.0\rlap{$^\dagger$} & 83.0 \\
    \Marlin{}-Suffix $M=4$ & 0 & Yes / No & 96.3 & 96.7 / 93.3 & 0.8 & 99.6 & 96.0 \\
    \cellcolor{rowtint}\Marlin{} $M=4$ (Prefix, soft $k=128$) & \cellcolor{rowtint}0 & \cellcolor{rowtint}Yes / No & \cellcolor{rowtint}98.8 & \cellcolor{rowtint}\textbf{99.1} / 96.7 & \cellcolor{rowtint}0.4 & \cellcolor{rowtint}99.6 & \cellcolor{rowtint}98.0 \\
    \cellcolor{rowtint}\textbf{\Marlin{} $M=4$ (Prefix, $k=1$ detached)} & \cellcolor{rowtint}0 & \cellcolor{rowtint}Yes / No & \cellcolor{rowtint}\textbf{99.2} & \cellcolor{rowtint}\textbf{99.1 / 100.0} & \cellcolor{rowtint}\textbf{0.0} & \cellcolor{rowtint}\textbf{100.0} & \cellcolor{rowtint}\textbf{100.0} \\
    \bottomrule
  \end{tabular}}
\end{table}

Both vocabulary projection and dedicated KV slots are needed in these short runs (Table~\ref{tab:ablations}). When we keep four prefix or suffix KV slots and matched auxiliary supervision and replace $\Phi_k$ with RMS-matched raw hidden states following Coconut \citep{hao2024coconut}, strict accuracy and swap flips fall to 0.0\% even though Phase-1 bridge recall stays near 89\%. Using vocabulary projection in place through DiscoLoop with no dedicated KV slots stays near zero too.

Next we separate soft token mixing from prefix KV placement. Replacing soft top-$k$ mixing with \emph{detached} discrete argmax ($k = 1$, hard lookup in $\Ein$ with RMS matching and stop-gradient) inside the same prefix slots reaches 99.2\% strict accuracy against 98.8\% for soft $\Phi_k$ ($p = 1.000$, Figure~\ref{fig:ablation}), with 0.0\% bridge leakage and 100.0\% swap sensitivity (Table~\ref{tab:ablations}). Over 956 calls at evaluation, the soft top-128 distribution puts 0.9998 mean probability on the top token (effective support 1.002). Supervised soft mixing adds no gain. Supervised routing instead comes from pairing prefix KV slots with vocabulary projection.

Continuous differentiability through $\Phi_k$ matters when we remove bridge labels ($\lambda_{\mathrm{aux}} = 0$). Without bridge labels, detached argmax blocks gradient flow from the final answer back to Phase~1. Even with no bridge labels and no prompt dropout, ungated \Marlin{} with one slot reaches 51.4\%, whereas an earlier gated epoch-1 checkpoint from a two-epoch cosine run drops to 2.5\% (Table~\ref{tab:ablations}, $^\star$). The two runs do not share an identical learning-rate decay schedule, but the collapse is consistent with a learned gate shutting off the slot early in training. Adding random prompt dropout ($p_{\mathrm{drop}} = 0.5$) forces Phase~2 to read the slot and brings label-free \Marlin{} with one slot to 85.2\% accuracy (nearly 95\% on single-token bridges), with strong swap flips and low bridge leakage. Native Ouro and DiscoLoop stay at 0.0\% under the same masked loss.

We also test how slot count and slot position trade accuracy against KV cache reuse (Table~\ref{tab:ablations}). One slot solves single-token bridges reliably (95.3\%) but misses nearly all multi-token names since one projected vector cannot hold multiple BPE tokens, with four slots lifting multi-token accuracy to 96.7\%. Moving those four slots to the suffix (\Marlin{}-Suffix) reaches 96.3\% against 98.8\% for the prefix, a non-significant gap on one seed ($p = 0.141$) that trades a small margin on short prompts for full Phase-1 KV cache reuse on long prompts (Section~\ref{sec:latency}).

\subsection{Multi-Hop Iteration Over Memorized Deterministic Transitions}
\label{sec:depth_extrap}

\begin{figure}[!b]
  \centering
  \includegraphics[width=\linewidth]{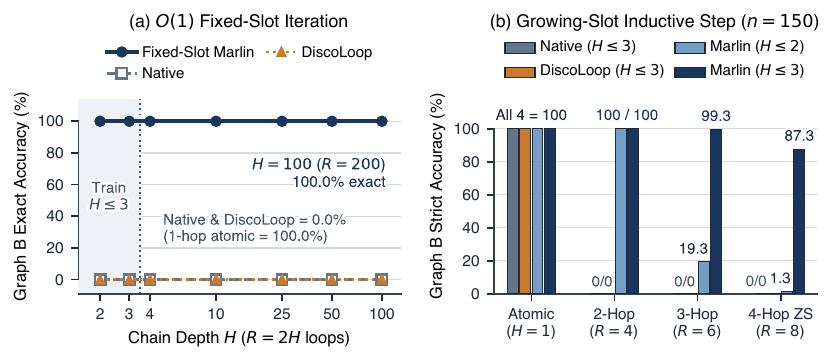}
  \caption{\textbf{Zero-shot multi-hop iteration on entity-disjoint Graph~B (Ouro-1.4B, trained only on $H \le 3$).} (a) Fixed-Slot Overwrite holds 100.0\% exact accuracy across depths $H \in \{2, 3, 4, 10, 25, 50, 100\}$ ($R = 2H$ loops, $n = 100$ starts) over memorized deterministic cycle transitions while Native and DiscoLoop remain at 0.0\%. (b) Growing-slot \Marlin{} ($n = 150$) generalizes zero-shot to 4 hops once trained with an inductive step ($H \le 3$), whereas $H \le 2$ training collapses.}
  \label{fig:extrap}
\end{figure}

We next test whether training on short chains ($H \le 3$) on Graph~A transfers to deeper walks on disjoint Graph~B (Figure~\ref{fig:extrap}, full table in Appendix~\ref{app:stats}). All models memorize every atomic edge of Graph~B, but Native Ouro and DiscoLoop fail at every depth beyond one hop. In Figure~\ref{fig:extrap}(b), \Marlin{} with growing slots trained up to three hops holds strong accuracy on unseen four-hop walks ($p < 10^{-50}$), while the same model trained only up to two hops drops at three hops and collapses at four. The model needs at least one inductive step ($H = 3$) in training to apply its lookup rule at deeper hops and avoid fitting a fixed two-hop template.

The growing-slot layout shifts token positions and expands memory linearly with depth. To keep memory constant, we test Fixed-Slot Overwrite (Eqs.~\eqref{eq:fixed_slot_seq} and~\eqref{eq:fixed_slot}) on 10 disjoint 105-cycles of Graph~B after training up to three hops. This task tests \emph{exact} iteration over memorized deterministic transitions, not general reasoning: all 1,050 atomic edges of Graph~B appear in training (41.2\% of training rows) with single-token nodes, uniform transitions, and an externally supplied loop budget $R = 2H$. Every multi-hop walk on Graph~B and every depth past three stays unseen. In Figure~\ref{fig:extrap}(a), Fixed-Slot \Marlin{} holds 100.0\% exact accuracy through $H = 100$ ($R = 200$ loops). Native Ouro and DiscoLoop stay at 0.0\%. We hypothesize that keeping sequence length at $T+1$ and reusing pretrained loop indices $r \in \{1, 2\}$ works with vocabulary projection to stop state drift under noiseless lookup. We did not run a fixed-register raw hidden state control to separate vocabulary projection from the fixed register. Any imperfect recall $p < 1$ on one hop would still decay as $p^H$.

\subsection{Open-Domain Transfer and Non-Latin Tokenization}
\label{sec:realworld}

\begin{table}[!t]
  \centering
  \caption{\textbf{Open-domain Wikipedia composition (TwoHopFact, 26 unseen relation types, $n=1{,}200$) and general LM evaluation (Ouro-1.4B).} Fine-tuned arms share model-known hop-1 filtering and raw $R=4$ WikiText-2 replay. Real swap reports $e_1$-masked flip / no-swap control ($n_{\mathrm{pairs}} = 34, 27, 18, 28$ for 1.4B and 55 for base 2.6B, using 0-based partial-span masking on tokens $1\dots\text{end}$). Net (pp) uses exact counts, and Keep-$A$ is unswapped retention. WT2 (8,192 tokens) and ARC-E/C ($n=200$) run at $R=4$ ($R=1$ dense Qwen3). Best 1.4B metric in \textbf{bold}.}
  \label{tab:realworld}
  \resizebox{\textwidth}{!}{%
  \footnotesize%
  \renewcommand{\arraystretch}{0.92}%
  \setlength{\tabcolsep}{3.0pt}%
  \begin{tabular}{lrrrrrrrrrr}
    \toprule
    \textbf{Model / Variant} & \textbf{H1 / H2} & \textbf{THF $C(R)$} & \textbf{Both} & \textbf{Raw} & \textbf{P1 $e_2$} & \textbf{Swap / Ctrl} & \textbf{Net} & \textbf{Keep-$A$} & \textbf{WT2} & \textbf{ARC-E / C} \\
     & \textbf{(\%)} & \textbf{(\%)} & \textbf{Known} & \textbf{2-Hop} & \textbf{EM} & \textbf{(\%)} & \textbf{(pp)} & \textbf{(\%)} & \textbf{PPL\,$\downarrow$} & \textbf{($n{=}200$)} \\
    \midrule
    \refmuted{Base Qwen3-1.7B (Dense)} & \refmuted{11.4 / 38.8} & \refmuted{72.2} & \refmuted{54} & \refmuted{23.8} & \refmuted{0.0} & \refmuted{---} & \refmuted{---} & \refmuted{---} & \refmuted{17.85} & \refmuted{68.0 / 46.0} \\
    \refmuted{Base Qwen3-4B (Dense)} & \refmuted{16.8 / 43.6} & \refmuted{65.2} & \refmuted{89} & \refmuted{25.6} & \refmuted{0.0} & \refmuted{---} & \refmuted{---} & \refmuted{---} & \refmuted{14.82} & \refmuted{65.5 / 47.0} \\
    \midrule
    Base Ouro-1.4B & \textbf{11.9} / 39.0 & 64.3 & 56 & 23.1 & 0.2 & 5.9 / 2.9 & $+2.9$ & 14.7 & 17.32 & 72.5 / 48.5 \\
    Native (+aux +replay) & 9.8 / 41.0 & 75.6 & 45 & 25.7 & 1.7 & 14.8 / 14.8 & $+0.0$ & 37.0 & 17.90 & 79.0 / \textbf{56.5} \\
    DiscoLoop (+aux +replay) & 8.5 / 36.4 & 63.6 & 33 & 23.6 & 1.5 & 61.1 / 5.6 & $+55.6$ & 72.2 & 17.28 & 79.5 / 55.5 \\
    \cellcolor{rowtint}\textbf{\Marlin{} ($M=6$)} & \cellcolor{rowtint}9.2 / \textbf{41.8} & \cellcolor{rowtint}\textbf{83.0} & \cellcolor{rowtint}47 & \cellcolor{rowtint}\textbf{28.6} & \cellcolor{rowtint}\textbf{7.2} & \cellcolor{rowtint}\textbf{64.3 / 0.0} & \cellcolor{rowtint}$\mathbf{+64.3}$ & \cellcolor{rowtint}\textbf{85.7} & \cellcolor{rowtint}\textbf{17.00} & \cellcolor{rowtint}\textbf{80.0} / 54.5 \\
    \midrule
    \refmuted{Base Ouro-2.6B} & \refmuted{15.9 / 45.8} & \refmuted{61.4} & \refmuted{83} & \refmuted{26.9} & \refmuted{0.4} & \refmuted{1.8 / 1.8} & \refmuted{$+0.0$} & \refmuted{10.9} & \refmuted{15.37} & \refmuted{74.0 / 53.0} \\
    \bottomrule
  \end{tabular}}
\end{table}

Base 1.4B recalls few real Wikipedia pairs, making transfer noisier. In our first runs on unfiltered TwoHopFact pairs with Phase-1 WikiText-2 replay, perplexity degraded on both \Marlin{} and DiscoLoop.\footnote{Appendix~\ref{app:t3v1} gives the full unfiltered ablation, where switching jointly to model-known training filtering and standard four-loop WikiText-2 replay improved perplexity from 21.08 to 17.00 for \Marlin{} and from 20.19 to 17.28 for DiscoLoop.} Every fine-tuned model in Table~\ref{tab:realworld} uses two uniform controls: filtering training pairs to hop-1 facts that the base model already knows, and running WikiText-2 replay through standard four-loop passes.

Table~\ref{tab:realworld} shows that \Marlin{} with six slots brings conditioned composability $C(R)$ on unseen Wikipedia relations to 83.0\%, above Base Ouro-1.4B and dense Qwen3-4B ($p \le 0.046$). At 1.4B scale, however, the subset where the model knows both hops stays small, so the $C(R)$ interval for \Marlin{} overlaps fine-tuned Native (75.6\%, $p = 0.445$) and DiscoLoop. Raw two-hop accuracy also overlaps Native after improving over Base. Masked swaps on real Wikipedia entities show a clearer gap over Native ($p = 2.7 \times 10^{-4}$). We observe strong net swap lift and zero false control flips on those masked swaps, with higher full-split Phase-1 bridge recall (7.2\% vs.\ 1.7\% for Native, Table~\ref{tab:realworld}).

DiscoLoop also keeps strong masked swap flips on its smaller known subset, though its hop-2 recall and $C(R)$ drop. On \emph{unmasked} swaps where prompt entity $e_1$ stays visible in the prompt, \Marlin{} flips only 7.1\% of predictions against 61.1\% for DiscoLoop. We hypothesize that Wikipedia prompts give strong cues around the visible prompt entity $e_1$ that Phase~2 keeps attending to in the prompt, while DiscoLoop edits the prompt in place and cannot bypass the swapped state as easily. Standard four-loop decoding with \Marlin{} lowers WikiText-2 perplexity slightly, and all three fine-tuned arms make similar gains over Base on ARC-Easy and ARC-Challenge within noise of one another (54.5\% vs.\ 56.5\% on ARC-Challenge, Table~\ref{tab:realworld}). Both SOCRATES and the strict zero-entity-overlap TwoHopFact split have low hop recall at 1.4B scale. Each model knows only a few pairs on those splits, so $C(R)$ estimates are not stable (Appendix~\ref{app:stats}).

\paragraph{Non-Latin Tokenization Probe (Greek).}
Following work on multilingual depth penalties in looped models \citep{chollangi2026depthtax}, we test Ouro-1.4B on disjoint Greek chains whose Greek bridges span 5--11 BPE tokens. Every model memorizes all atomic Greek facts. With ten slots, Phase-1 \Marlin{} recovers 82.5\% of unseen Greek bridges verbatim (11-token Greek bridges lose one token), while Native and DiscoLoop recover none ($p < 10^{-14}$). With only 60 Greek training chains and no Phase-2 prompt dropout, Phase~2 overfits the training chains and leaves all three models at 0.0\% accuracy. Multi-slot projection transfers to Greek in Phase~1, though Phase-2 prefix routing needs more training chains or prompt dropout to generalize on Greek.

\subsection{Inference Latency and Prompt-Length Scaling}
\label{sec:latency}

\begin{table}[!t]
  \centering
  \caption{\textbf{Measured wall-clock inference latency (ms/query, CUDA-synchronized, BF16 KV-cached eager SDPA, 15--22 token prompts).} Ouro-1.4B and Ouro-2.6B ran in one unified NVIDIA H100 PCIe session ($n=48$ at $bs=1$, $n=64$ at $bs=16$), including 7-token Bridge-CoT and KV-reusing \Marlin{}-Suffix. $^\ddagger$Dory1.0-4B ran on NVIDIA H200 via HuggingFace \texttt{generate} ($n=32$ at $bs=1$, $n=96$ at $bs=16$). Speedups compare exact mean latencies against 7-token and 24-token CoT (fastest per block in \textbf{bold}). $^\dagger$Accuracy not separately trained for dashed rows (Ouro-1.4B Prefix $M=1$ scores 84.8\% aux, 85.2\% zero-aux).}
  \label{tab:latency}
  \resizebox{\textwidth}{!}{%
  \scriptsize%
  \renewcommand{\arraystretch}{0.92}%
  \setlength{\tabcolsep}{3.2pt}%
  \begin{tabular}{llrrrrrrrr}
    \toprule
    & & & & \multicolumn{2}{c}{\textbf{Batch Size 1}} & \multicolumn{4}{c}{\textbf{Batch Size 16}} \\
    \cmidrule(lr){5-6} \cmidrule(lr){7-10}
    \textbf{Model} & \textbf{Decoding Mode} & \textbf{2-Hop} & \textbf{Tok} & \textbf{Latency} & \textbf{vs.\ 7t / 24t} & \textbf{Latency} & \textbf{QPS} & \textbf{vs.\ 7t} & \textbf{vs.\ 24t} \\
     & & \textbf{Acc (\%)} & & \textbf{(ms/q)} & \textbf{Speedup} & \textbf{(ms/q)} & \textbf{(q/s)} & \textbf{CoT} & \textbf{CoT} \\
    \midrule
    \multirow{7}{*}{Ouro-1.4B (H100)} & Native $R=4$ Full CoT & 66.7 & 24 & 1584.2 & $0.3\times$ / $1.0\times$ & 102.77 & 9.7 & $0.3\times$ & $1.0\times$ \\
     & Native $R=4$ Bridge-CoT & ---\rlap{$^\dagger$} & 7 & 480.1 & $1.0\times$ / $3.3\times$ & 30.48 & 32.8 & $1.0\times$ & $3.4\times$ \\
     & Native $R=4$ No-CoT & 0.0 & 3 & 219.3 & $2.2\times$ / $7.2\times$ & 12.46 & 80.3 & $2.4\times$ & $8.2\times$ \\
     & \cellcolor{rowtint}\Marlin{}-Prefix $M=4$ & \cellcolor{rowtint}98.8 & \cellcolor{rowtint}3 & \cellcolor{rowtint}251.7 & \cellcolor{rowtint}$1.9\times$ / $6.3\times$ & \cellcolor{rowtint}14.66 & \cellcolor{rowtint}68.2 & \cellcolor{rowtint}$2.1\times$ & \cellcolor{rowtint}$7.0\times$ \\
     & \cellcolor{rowtint}\Marlin{}-Suffix $M=4$ & \cellcolor{rowtint}96.3 & \cellcolor{rowtint}3 & \cellcolor{rowtint}231.9 & \cellcolor{rowtint}$2.1\times$ / $6.8\times$ & \cellcolor{rowtint}14.45 & \cellcolor{rowtint}69.2 & \cellcolor{rowtint}$2.1\times$ & \cellcolor{rowtint}$7.1\times$ \\
     & \Marlin{}-Prefix $M=1$ & 84.8\rlap{$^\dagger$} & 3 & 145.0 & $3.3\times$ / $10.9\times$ & 8.42 & 118.7 & $3.6\times$ & $12.2\times$ \\
     & \Marlin{}-Suffix $M=1$ & ---\rlap{$^\dagger$} & 3 & \textbf{134.4} & $\mathbf{3.6\times}$ / $\mathbf{11.8\times}$ & \textbf{8.26} & \textbf{121.0} & $\mathbf{3.7\times}$ & $\mathbf{12.4\times}$ \\
    \midrule
    \multirow{7}{*}{Ouro-2.6B (H100)} & Native $R=4$ Full CoT & 57.6 & 24 & 3230.4 & $0.3\times$ / $1.0\times$ & 203.88 & 4.9 & $0.3\times$ & $1.0\times$ \\
     & Native $R=4$ Bridge-CoT & ---\rlap{$^\dagger$} & 7 & 945.4 & $1.0\times$ / $3.4\times$ & 58.89 & 17.0 & $1.0\times$ & $3.5\times$ \\
     & Native $R=4$ No-CoT & 0.0 & 3 & 403.9 & $2.3\times$ / $8.0\times$ & 25.09 & 39.9 & $2.3\times$ & $8.1\times$ \\
     & \cellcolor{rowtint}\Marlin{}-Prefix $M=4$ & \cellcolor{rowtint}99.6 & \cellcolor{rowtint}3 & \cellcolor{rowtint}464.0 & \cellcolor{rowtint}$2.0\times$ / $7.0\times$ & \cellcolor{rowtint}28.94 & \cellcolor{rowtint}34.6 & \cellcolor{rowtint}$2.0\times$ & \cellcolor{rowtint}$7.0\times$ \\
     & \cellcolor{rowtint}\Marlin{}-Suffix $M=4$ & \cellcolor{rowtint}---\rlap{$^\dagger$} & \cellcolor{rowtint}3 & \cellcolor{rowtint}472.5 & \cellcolor{rowtint}$2.0\times$ / $6.8\times$ & \cellcolor{rowtint}28.53 & \cellcolor{rowtint}35.1 & \cellcolor{rowtint}$2.1\times$ & \cellcolor{rowtint}$7.1\times$ \\
     & \Marlin{}-Prefix $M=1$ & ---\rlap{$^\dagger$} & 3 & \textbf{262.5} & $\mathbf{3.6\times}$ / $\mathbf{12.3\times}$ & 17.38 & 57.5 & $3.4\times$ & $11.7\times$ \\
     & \Marlin{}-Suffix $M=1$ & ---\rlap{$^\dagger$} & 3 & 267.4 & $3.5\times$ / $12.1\times$ & \textbf{16.25} & \textbf{61.6} & $\mathbf{3.6\times}$ & $\mathbf{12.5\times}$ \\
    \midrule
    \multirow{4}{*}{Dory1.0-4B (H200)$^\ddagger$} & Native $R=4$ Full CoT & 79.8 & 24 & 836.1 & --- / $1.0\times$ & 51.48 & 19.4 & --- & $1.0\times$ \\
     & Native $R=4$ No-CoT & 0.0 & 3 & \textbf{109.1} & --- / $\mathbf{7.7\times}$ & \textbf{6.53} & \textbf{153.1} & --- & $\mathbf{7.9\times}$ \\
     & \cellcolor{rowtint}\Marlin{} $M=4$ ($1{+}1$) & \cellcolor{rowtint}98.4 & \cellcolor{rowtint}3 & \cellcolor{rowtint}252.0 & \cellcolor{rowtint}--- / $3.3\times$ & \cellcolor{rowtint}16.53 & \cellcolor{rowtint}60.5 & \cellcolor{rowtint}--- & \cellcolor{rowtint}$3.1\times$ \\
     & \Marlin{} $M=1$ ($1{+}1$) & ---\rlap{$^\dagger$} & 3 & 144.2 & --- / $5.8\times$ & 9.26 & 108.0 & --- & $5.6\times$ \\
    \bottomrule
  \end{tabular}}
\end{table}

Timing latent decoding only against full CoT can overstate latency gains, so we time both Ouro models on one NVIDIA H100 PCIe against full CoT and a minimal bridge CoT baseline (Table~\ref{tab:latency}). We find that \Marlin{} with four slots runs six to seven times faster than full CoT on short prompts and roughly twofold faster than minimal bridge CoT at both batch sizes by splitting the four native loops into two loops per phase in place of running all four loops on every bridge token. A minimal bridge CoT baseline at matched $R = 2$ depth, not trained here, would match \Marlin{}-Suffix latency. One slot lowers latency below Native No-CoT, though the model loses multi-token bridge accuracy (Table~\ref{tab:ablations}). We also time Dory1.0-4B on an H200 using HuggingFace generation, where \Marlin{} with four slots runs about three times faster than full CoT. That speedup is smaller than on Ouro since each phase and incremental slot step repeats Dory's 16 non-recurrent input and output blocks (180 sequential block passes before the first answer token, compared to 96 native).

\begin{figure}[!b]
  \centering
  \includegraphics[width=\linewidth]{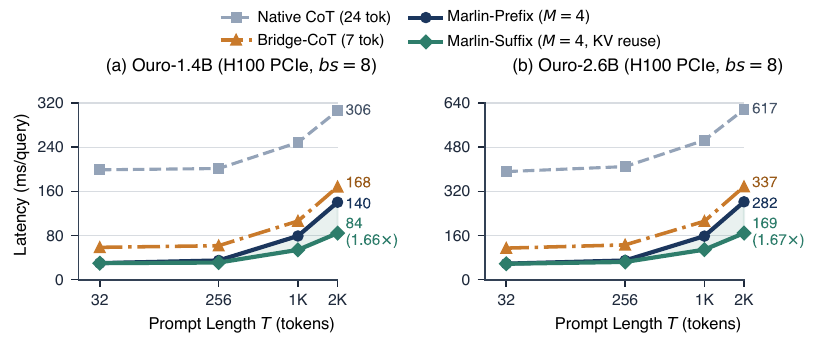}
  \caption{\textbf{Measured prompt-length latency crossover on NVIDIA H100 PCIe ($bs = 8$, $T \in \{32,\allowbreak\, 256,\allowbreak\, 1024,\allowbreak\, 2048\}$).} On Ouro-1.4B (a) and Ouro-2.6B (b), \Marlin{}-Prefix ($M=4$) pays Phase-2 prompt re-prefill as $T$ grows, whereas \Marlin{}-Suffix reuses the Phase-1 KV cache directly, running 1.66--1.67$\times$ faster than Prefix at $T = 2048$ and keeping a 1.95--2.00$\times$ margin over 7-token Bridge-CoT.}
  \label{fig:crossover}
\end{figure}

Prefix placement adds latency on long prompts, as shifting prompt positions by $+M$ forces Phase~2 to re-prefill $x_{2:T}$ and blocks prefix KV cache sharing between queries. Figure~\ref{fig:crossover} shows this latency crossover on Ouro-1.4B in panel~(a) and Ouro-2.6B in panel~(b) from $T = 32$ to $2{,}048$ tokens at batch size 8 (full latency tables for batch sizes 1 and 8 appear in Appendix~\ref{app:stats}). Prefix and Suffix start tied in latency on short prompts before Suffix pulls ahead once prompt prefill dominates. At 2,048 tokens, KV-reusing \Marlin{}-Suffix runs 1.66--1.67$\times$ faster than \Marlin{}-Prefix on both Ouro models and keeps a twofold latency margin over minimal bridge CoT as Prefix moves toward parity. Kernel overhead at batch size 1 hides that latency gap until 2,048 tokens, where Suffix runs faster than Prefix by about 11\%. Larger slot budgets also add Phase-1 slot steps, e.g., batched GSM8K decoding with $M = 16$ slots runs $2.56\times$ slower than fine-tuned Native No-CoT.

\subsection{Fixed-Window Capacity on GSM8K and CRUXEval}
\label{sec:gsm8k_boundary}

\begin{table}[!htb]
  \centering
  \caption{\textbf{Bounded-window capacity on GSM8K ($n=1{,}319$) and CRUXEval ($n=200$).} Exact match (\%) for silent \Marlin{} ($M=16$ GSM8K, $2 \times 12$ CRUXEval), best no-CoT in \textbf{bold} (all $p > 0.41$). Gray Explicit CoT shows unbounded traces.}
  \label{tab:boundary}
  \resizebox{\textwidth}{!}{%
  \scriptsize%
  \renewcommand{\arraystretch}{0.93}%
  \setlength{\tabcolsep}{4.0pt}%
  \begin{tabular}{@{}lrrrrrr@{}}
    \toprule
    \textbf{Benchmark (Model, $n$)} & \textbf{Base} & \textbf{DiscoLoop} & \textbf{Native No-CoT} & \textbf{\Marlin{}} & \textbf{Explicit CoT} & \textbf{Fisher $p$} \\
    \midrule
    GSM8K (Ouro-1.4B, $n=1{,}319$) & 11.8 & --- & 20.2 & \textbf{21.0} & \refmuted{74.4} & 0.665 \\
    CRUXEval (Ouro-1.4B, $n=200$) & 2.5 & 24.5 & \textbf{37.0} & 33.0 & \refmuted{42.0} & 0.463 \\
    CRUXEval (Ouro-2.6B, $n=200$) & 1.5 & 22.5 & \textbf{44.0} & 39.5 & \refmuted{48.5} & 0.417 \\
    \bottomrule
  \end{tabular}}
\end{table}

Fixed-slot windows saturate when reasoning traces vary in length (Table~\ref{tab:boundary}). On GSM8K \citep{cobbe2021gsm8k}, silent \Marlin{} with 16 slots matches fine-tuned Native No-CoT within noise ($p = 0.665$). Fine-tuned native explicit CoT (evaluated on the same Ouro-1.4B split under FP16 on a V100S, with DiscoLoop omitted from the single-phase BF16 GSM8K protocol) stays more than 50 points above both models. Phase-1 slots reveal two error modes. On multi-step problems, Phase~1 often writes valid arithmetic before hitting the 16-slot cap mid-number and clipping intermediate numbers that Phase~2 needs for the final answer. On harder problems, 16 soft slot steps often drift into repeated token loops.

Table~\ref{tab:boundary} shows the same fixed-window limit on CRUXEval \citep{gu2024cruxeval} at both Ouro scales. Two-phase \Marlin{} outperforms base models and DiscoLoop (for example, $p = 3.4 \times 10^{-4}$ over DiscoLoop on Ouro-2.6B). On Ouro-1.4B, filtering traces to mutated variables in a $2 \times 10$ slot run scores 32.0\% against 43.5\% for explicit CoT and does not close the gap. Fine-tuned Native No-CoT stays slightly ahead of silent \Marlin{} on both models within noise ($p > 0.41$), with explicit CoT highest on both scales (Table~\ref{tab:boundary}). When we inspect the Phase-1 slots on CRUXEval, we again see Phase~1 clipping Python lists and strings mid-value inside the 12-slot cap, which indicates that unbounded arithmetic and code execution need variable slot budgets, not a fixed slot window.

\section{Related Work}
\label{sec:related}

\paragraph{Looped Language Models.}
Depth recurrence with tied weights began with Universal Transformers \citep{dehghani2019universal} and scaled to open-weight looped models trained on trillions of tokens, including Huginn-3.5B \citep{geiping2025huginn}, Ouro-1.4B/2.6B \citep{zhu2025ouro}, and NVIDIA Dory1.0-4B \citep{fishman2026dory}. Newer looped models such as elastic latent recurrence \citep{ladhak2026elr} and Dory2.0-4B \citep{nvidia2026dory2} combine hybrid Gated DeltaProduct and attention layers with depth distillation, input re-injection $\tilde{s}_i = s_{i-1} + h^{\mathrm{in}}$, and gated adaptive delta updates $s_i = s_{i-1} + \hat{\beta}_i \odot (r_i - s_{i-1})$. Those looped models still update hidden states in place without dedicated bridge slots. Adapting our parameter-free projection interface to hybrid DeltaProduct layers remains open for future empirical evaluation. Other work on looped models targets separate parts of the loop: HelixLoop trains Loop Transition Blocks from scratch \citep{xiao2026helixloop}, \citet{williams2026branch} mix predictions from the final loop, SinkLoop reuses shallow prefill KV memory for long prompts \citep{zhang2026sinkloop}, and \citet{chollangi2026depthtax} measure extra loop depth on non-Latin scripts.

\paragraph{Continuous Latent Reasoning and Recurrent Working Memory.}
Several methods pass latent state forward with no CoT. Coconut \citep{hao2024coconut} feeds raw final hidden states back into dense models as suffix inputs over a multi-stage curriculum with no $\Wout \to \Ein$ projection. Table~\ref{tab:ablations} shows that raw hidden state controls in the same KV slots collapse to zero under brief adaptation. Soft-Thinking \citep{zhang2025softthinking} averages token embeddings into a growing dense suffix. In \Marlin{}, top-$k$ projection $\Phi_k$ pairs RMS scale matching with end-to-end differentiability so Phase~1 can find the bridge with no bridge labels or reinforcement learning, while Phase~2 writes the projected slots into prefix KV memory inside a looped model (Eq.~\eqref{eq:virtual_prefix}). Fixed-Slot Overwrite recycles one slot in $O(1)$ memory for Markovian chains. DiscoLoop \citep{fu2026discoloop} pretrains looped models from scratch with a gated residual projection in place at every token position and no KV slots for multi-token bridges. Recent work also shows that continuous prefixes can collapse into static vectors that ignore the prompt \citep{zheng2026continuity} and that one continuous vector has limited capacity \citep{hai2026structural}. Following the compute-commit-retrieve view of \citet{liang2026compute}, pairing vocabulary projection with KV slots in pretrained looped models avoids that static collapse and yields causal bridge swaps that read directly from the slots.

\section{Limitations}
\label{sec:limitations}

Fixed KV slots saturate once reasoning traces vary in length. On GSM8K, single-phase \Marlin{} with $M = 16$ slots shows no reliable gain over fine-tuned Native No-CoT ($p = 0.665$) and remains far behind explicit CoT, with two-phase \Marlin{} on CRUXEval likewise trailing Native No-CoT within noise ($p > 0.41$). Under bridge supervision, our detached $k = 1$ control shows soft mixtures are unnecessary. We tested label-free discovery only in one slot on Ouro-1.4B where the model rarely solved multi-token bridges. Fixed-Slot Overwrite applies strictly to single-state Markovian chains under an externally supplied horizon $H$ (branching problems require a growing KV memory). We did not run several additional controls, for example, a matched dense model run for two passes, an ablation removing RMS scaling or sweeping $(k, \tau)$, and a fixed-slot raw hidden state control for the 100-step chains on Graph~B.

On Wikipedia transfer at 1.4B scale, the $C(R)$ confidence interval for \Marlin{} still overlaps the fine-tuned Native model, and unmasked swaps stay well below DiscoLoop (7.1\% vs.\ 61.1\%). SOCRATES has too few known pairs. On Greek chains, Phase~1 recovers unseen multi-token bridges, but Phase~2 overfits on 60 training chains and scores zero end-to-end. Our latency timings also use eager SDPA instead of compiled serving kernels, and minimal bridge CoT was timed only at native $R = 4$ and not at matched $R = 2$ depth.

\section{Conclusion}
\label{sec:conclusion}

Pretrained looped models recall isolated facts in their weights, yet in-place recurrence gives later loops no KV memory for intermediate bridges. When we split the loop budget so Phase~1 projects intermediate states through the vocabulary into prefix KV slots, unseen synthetic accuracy recovers on four looped models, with causal bridge swaps confirming that the models read the bridge from those slots. In the Markovian setting, one fixed slot overwritten after BOS extends the same slot routing to 100-step chains over memorized deterministic transitions at constant KV memory.

The detached control separates two roles in our ablations. In supervised fine-tuning, vocabulary projection into KV slots accounts for bridge routing on its own with no soft mixtures, while continuous gradients through $\Phi_k$ matter when bridge labels are absent and Phase~1 must find the bridge under prompt dropout. On longer prompts, placing the slots in the suffix avoids prompt re-prefill in Phase~2 and keeps latency well below minimal bridge CoT. The main directions for future work are label-free bridge discovery past one slot and recurrent KV slots paired with adaptive halting on variable-length math and code.

{\small
\setlength{\bibsep}{0.0pt}
\bibliographystyle{plainnat}
\bibliography{references}
}

\clearpage
\appendix
\setlength{\parskip}{2.0pt plus 0.4pt minus 0.2pt}
\setlength{\textfloatsep}{4.5pt plus 1pt minus 1pt}
\setlength{\intextsep}{4.5pt plus 1pt minus 1pt}
\setlength{\floatsep}{4.5pt plus 1pt minus 1pt}
\Needspace{8\baselineskip}
\section{Unfiltered TwoHopFact Training and Replay Routing}
\label{app:t3v1}

Table~\ref{tab:t3v1} reports a joint ablation trained on unfiltered TwoHopFact relation pairs (where base Ouro-1.4B recalls 9.7\% of hop-1 facts) with WikiText-2 replay routed through Phase~1 rather than standard four-loop passes (Section~\ref{sec:realworld}). Under this unfiltered regime, \Marlin{} outperformed Native on conditioned composability, silent Phase-1 bridge recall, and masked causal swap net lift, while DiscoLoop reached higher $C(R)$, higher masked swap net lift, and lower perplexity at lower raw two-hop accuracy. Switching jointly to model-known training filtering and standard four-loop WikiText-2 replay resolved perplexity degradation for both DiscoLoop (20.19 to 17.28) and \Marlin{} (21.08 to 17.00), as Native shifted from 17.35 to 17.90 (Table~\ref{tab:realworld}).

\begin{table}[!htbp]
  \centering
  \caption{\textbf{Ablation on unfiltered TwoHopFact training pairs and Phase-1 WikiText-2 replay routing (Ouro-1.4B, $n=1{,}200$).} Compare against the uniform filtered protocol in Table~\ref{tab:realworld}. Best entry per metric column in \textbf{bold}.}
  \label{tab:t3v1}
  \resizebox{\textwidth}{!}{%
  \scriptsize%
  \setlength{\tabcolsep}{3.8pt}%
  \begin{tabular}{@{}lrrrrrrrrr@{}}
    \toprule
    \textbf{Variant (Unfiltered, Ouro-1.4B)} & \textbf{Hop-1} & \textbf{Hop-2} & \textbf{Raw} & \textbf{Both} & \textbf{THF $C(R)$} & \textbf{P1 $e_2$} & \textbf{Swap / Ctrl} & \textbf{WT2} & \textbf{ARC-E / C} \\
     & \textbf{(\%)} & \textbf{(\%)} & \textbf{2-Hop (\%)} & \textbf{Known} & \textbf{(\%)} & \textbf{EM (\%)} & \textbf{(\%)} & \textbf{PPL\,$\downarrow$} & \textbf{($n{=}200$, \%)} \\
    \midrule
    Native (+aux) & \textbf{15.2} & 42.8 & \textbf{29.2} & 87 & 64.4 & 2.1 & 20.0 / 18.0 & \textbf{17.35} & \textbf{74.0} / 51.0 \\
    DiscoLoop (+aux) & 12.2 & 36.4 & 26.7 & 54 & \textbf{77.8} & 2.4 & \textbf{30.0} / \textbf{6.7} & 20.19 & 70.0 / \textbf{51.5} \\
    \Marlin{} ($M=6$) & 10.7 & \textbf{43.7} & 29.0 & 56 & 69.6 & \textbf{6.2} & 28.9 / 21.1 & 21.08 & 73.0 / 48.0 \\
    \bottomrule
  \end{tabular}}
\end{table}

\Needspace{8\baselineskip}
\section{Statistical Tests, Sub-Slice Counts, and Long-Context Crossover Data}
\label{app:stats}

Table~\ref{tab:stats_audit} compiles exact two-sided Fisher tests, 95\% Wilson confidence intervals, and sparse sub-slice counts referenced across Sections~\ref{sec:main_results} through~\ref{sec:gsm8k_boundary}. As noted in Section~\ref{sec:setup}, per-item prediction arrays were not persisted for earlier checkpoints, so Fisher tests conservatively treat shared evaluation items as independent rather than paired (exact McNemar intervals require per-item logs), and TwoHopFact $C(R)$ compares model-selected both-known subsets rather than a common-support intersection. Table~\ref{tab:crossover} lists the full NVIDIA H100 PCIe crossover timings ($bs = 1$ and $bs = 8$, $T \in \{32, 256, 1024, 2048\}$) plotted in Figure~\ref{fig:crossover}.

\begin{table}[!htbp]
  \centering
  \caption{\textbf{Exact two-sided Fisher tests, 95\% Wilson confidence intervals, and sparse sub-slice counts.}}
  \label{tab:stats_audit}
  \scriptsize
  \renewcommand{\arraystretch}{0.87}
  \setlength{\tabcolsep}{1.3pt}
  \begin{tabular}{>{\raggedright\arraybackslash}p{1.48in}>{\raggedright\arraybackslash}p{0.96in}>{\raggedright\arraybackslash}p{1.14in}>{\raggedright\arraybackslash}p{0.82in}r}
    \toprule
    \textbf{Comparison} & \textbf{Counts} & \textbf{95\% Wilson CIs (\%)} & \textbf{Notes} & \textbf{$p$} \\
    \midrule
    Balesni (\Marlin{} vs.\ Native, $n=243$) & 232--242 vs.\ 0 & $[92.1, 99.9]$ / $[0.0, 1.6]$ & All 5 runs & $<\!10^{-100}$ \\
    $k=1$ Detached vs.\ Soft $M=4$ ($n=243$) & 241 vs.\ 240 & $[97.0, 99.8]$ / $[96.4, 99.6]$ & Top-1 prob 0.9998 & $1.000$ \\
    Prefix vs.\ Suffix $M=4$ ($n=243$) & 240 vs.\ 234 & $[96.4, 99.6]$ / $[93.1, 98.0]$ & Not sig.\ (1 seed) & $0.141$ \\
    Growing-Slot 4-Hop ZS ($n=150$) & 131 vs.\ 0 & $[81.1, 91.7]$ / $[0.0, 2.5]$ & $H \le 2$ gets 2/150 & $<\!10^{-50}$ \\
    Wiki $C(R)$ \Marlin{} vs.\ Native & 39/47 vs.\ 34/45 & $[69.9, 91.1]$ / $[61.3, 85.8]$ & Overlapping CIs & $0.445$ \\
    Wiki $C(R)$ vs.\ Base / Qwen4B / Disco & 39/47 vs.\ 36/56, 58/89, 21/33 & $[69.9, 91.1]$ / $[46.6, 77.8]$ & Union baseline CI & $0.045, 0.030, 0.067$ \\
    Wiki Raw 2-Hop ($n=1{,}200$) & 343 vs.\ 308 & $[26.1, 31.2]$ / $[23.3, 28.2]$ & vs.\ Base $p=0.0024$ & $0.118$ \\
    Wiki Swap \Marlin{} vs.\ Native & 18/28 vs.\ 4/27 & $[45.8, 79.3]$ / $[5.9, 32.5]$ & Unmasked 2/28 & $2.7 \times 10^{-4}$ \\
    Wiki Swap \Marlin{} vs.\ Disco & 18/28 vs.\ 11/18 & $[45.8, 79.3]$ / $[38.6, 79.7]$ & Disco unm.\ 11/18 & $1.000$ \\
    Wiki Zero-Entity-Overlap ($n=473$) & Raw 22 vs.\ 8, $C(R)$ 2/4 vs.\ 2/3 & --- & Raw EM $p$-value & $0.015$ \\
    SOCRATES Zero-Shot ($n=1{,}200$) & \Marlin{} 0/2, Nat.\ 0/3, Disco 0/1 & --- & Base 1/3 (2.6B 3/6) & --- \\
    ARC-Challenge ($n=200$, $R=4$) & 109/200 vs.\ 113/200 & $[47.6, 61.3]$ / $[49.6, 63.2]$ & Sampling noise & $0.763$ \\
    Greek P1 Bridge EM ($n=40$) & 33/40 vs.\ 0/40 & $[68.1, 91.3]$ / $[0.0, 8.8]$ & 2-hop 0/40 all & $<\!10^{-14}$ \\
    GSM8K 1-Phase $M=16$ ($n=1{,}319$) & 277 vs.\ 267 & $[18.9, 23.3]$ / $[18.2, 22.5]$ & Base 156/1,319 & $0.665$ \\
    CRUXEval 1.4B (\Marlin{} vs.\ Nat., $n=200$) & 66 vs.\ 74 & $[26.9, 39.8]$ / $[30.6, 43.9]$ & Base 5, Disco 49, CoT 84 & $0.463$ \\
    CRUXEval 2.6B (\Marlin{} vs.\ Nat., $n=200$) & 79 vs.\ 88 & $[33.0, 46.4]$ / $[37.3, 50.9]$ & Base 3, Disco 45, CoT 97 & $0.417$ \\
    \bottomrule
  \end{tabular}
\end{table}

\begin{table}[!htbp]
  \centering
  \caption{\textbf{Zero-shot 100-step exact iteration on entity-disjoint Graph~B (Ouro-1.4B, 100 starts across 10 disjoint 105-cycles, trained on $H \le 3$).} Exact accuracy (\%) at constant sequence length $T+1$ for $s \ge 2$ and externally supplied loop horizon $R = 2H$.}
  \label{tab:extrap}
  \scriptsize
  \renewcommand{\arraystretch}{0.90}
  \setlength{\tabcolsep}{3.4pt}
  \begin{tabular}{lrrrrrrrrr}
    \toprule
    & & & \multicolumn{2}{c}{\textbf{In-Dist. ($H$)}} & \multicolumn{5}{c}{\textbf{Zero-Shot Extrapolation ($H$)}} \\
    \cmidrule(lr){4-5} \cmidrule(lr){6-10}
    \textbf{Method (Ouro-1.4B)} & \textbf{Params} & \textbf{Atomic} & \textbf{2} & \textbf{3} & \textbf{4} & \textbf{10} & \textbf{25} & \textbf{50} & \textbf{100} \\
    \midrule
    Native ($R=2H$) & 0 & 100.0 & 0.0 & 0.0 & 0.0 & 0.0 & 0.0 & 0.0 & 0.0 \\
    DiscoLoop ($R=2H$) & 2,049 & 100.0 & 0.0 & 0.0 & 0.0 & 0.0 & 0.0 & 0.0 & 0.0 \\
    \cellcolor{rowtint}\textbf{Fixed-Slot \Marlin{} ($R=2H$)} & \cellcolor{rowtint}0 & \cellcolor{rowtint}100.0 & \cellcolor{rowtint}\textbf{100.0} & \cellcolor{rowtint}\textbf{100.0} & \cellcolor{rowtint}\textbf{100.0} & \cellcolor{rowtint}\textbf{100.0} & \cellcolor{rowtint}\textbf{100.0} & \cellcolor{rowtint}\textbf{100.0} & \cellcolor{rowtint}\textbf{100.0} \\
    \bottomrule
  \end{tabular}
\end{table}

\begin{table}[!htbp]
  \centering
  \caption{\textbf{Long-context latency crossover on NVIDIA H100 PCIe (ms/query across prompt lengths $T \in \{32, 256, 1024, 2048\}$).} Compares 24-token CoT, 7-token Bridge-CoT, \Marlin{}-Prefix ($M=4$), and KV-reusing \Marlin{}-Suffix ($M=4$). Fastest entry per row in \textbf{bold}.}
  \label{tab:crossover}
  \resizebox{\textwidth}{!}{%
  \scriptsize%
  \setlength{\tabcolsep}{4.0pt}%
  \begin{tabular}{@{}lrrrrrrrrr@{}}
    \toprule
    & & \multicolumn{4}{c}{\textbf{Batch Size 1 (ms/query)}} & \multicolumn{4}{c}{\textbf{Batch Size 8 (ms/query)}} \\
    \cmidrule(lr){3-6} \cmidrule(lr){7-10}
    \textbf{Model} & \textbf{Prompt $T$} & \textbf{CoT (24t)} & \textbf{Bridge (7t)} & \textbf{Prefix} & \textbf{Suffix} & \textbf{CoT (24t)} & \textbf{Bridge (7t)} & \textbf{Prefix} & \textbf{Suffix} \\
    \midrule
    \multirow{4}{*}{Ouro-1.4B} & 32 & 1566.05 & 458.95 & 233.89 & \textbf{233.74} & 199.10 & 58.55 & 30.00 & \textbf{29.90} \\
     & 256 & 1589.03 & 463.18 & 232.50 & \textbf{227.63} & 201.40 & 61.56 & 34.83 & \textbf{31.03} \\
     & 1024 & 1580.34 & 457.66 & 234.31 & \textbf{231.69} & 248.65 & 106.17 & 79.20 & \textbf{53.98} \\
     & 2048 & 1675.44 & 533.26 & 286.13 & \textbf{258.57} & 305.90 & 168.15 & 140.36 & \textbf{84.31} \\
    \midrule
    \multirow{4}{*}{Ouro-2.6B} & 32 & 3117.45 & 912.80 & 462.43 & \textbf{455.15} & 391.67 & 114.31 & 58.11 & \textbf{57.55} \\
     & 256 & 3178.85 & 910.59 & 492.74 & \textbf{491.52} & 409.84 & 126.10 & 69.58 & \textbf{64.22} \\
     & 1024 & 3185.81 & 958.55 & \textbf{466.64} & 468.04 & 505.34 & 211.68 & 157.90 & \textbf{108.81} \\
     & 2048 & 3414.64 & 1072.85 & 585.73 & \textbf{524.31} & 616.83 & 337.35 & 282.17 & \textbf{168.79} \\
    \bottomrule
  \end{tabular}}
\end{table}

\Needspace{8\baselineskip}
\section{Training Details and Hyperparameters}
\label{app:hparams}

Full fine-tuning runs use FP32 master weights, mixed-precision autocast (BF16 on Ampere/Hopper GPUs and FP16 on V100S-32GB CRUXEval runs), and 8-bit paged AdamW with weight decay $0.01$ on backbone parameters, zero weight decay on projection gates, gradient clip $1.0$, and cosine decay to 10\% of peak learning rate (LR). Huginn-3.5B LoRA ($r=64, \alpha=128$) loads the frozen base in BF16 with FP32 adapters. Both LoRA and full fine-tuning match truncated backpropagation through time (BPTT) across variants, where native uses step schedule $(12, 4)$ for final-answer CE plus a separate gradient-tracked $(6, 2)$ pass for mid-loop $\mathcal{L}_{\mathrm{aux}}$ at $K_1=8$, matching \Marlin{}'s $(6, 2)+(6, 2)$ schedule. Linear warmup is 5\% of steps on Balesni, depth extrapolation, Wikipedia, and GSM8K, 6\% on Greek, and 8\% on CRUXEval. Projection gates (DiscoLoop and Table~\ref{tab:ablations} gated \Marlin{}) use peak LR $3 \times 10^{-3}$ across all runs. Exact per-benchmark schedules follow.
\begin{itemize}\setlength{\itemsep}{0pt}\setlength{\parskip}{0.5pt}
  \item \textbf{Balesni (68,580 train examples, 13,500 direct two-hop).} 1 epoch, effective batch 64, $\lambda_{\mathrm{aux}} = 0.5$ (or 0 for zero-aux), slots $M \in \{1, 4\}$. Peak LR is $3.0 \times 10^{-5}$ for Ouro-1.4B (including the detached $k = 1$ control) and Qwen3-1.7B, $2.5 \times 10^{-5}$ for Ouro-2.6B, $2.0 \times 10^{-4}$ for Huginn-3.5B LoRA, and $2.0 \times 10^{-5}$ for Huginn-3.5B Full and Dory1.0-4B ($1{+}1$).
  \item \textbf{Depth extrapolation (Graph~A, $H \le 3$).} Ouro-1.4B, peak LR $3.0 \times 10^{-5}$, effective batch 64, $M = 1$, $\lambda_{\mathrm{aux}} = 0.5$. Growing-slot trains 2 epochs on 300 Graph~A and 150 Graph~B disjoint 5-node chains. Fixed-Slot Overwrite trains 3 epochs on Graph~A (500 nodes across 100 disjoint 5-cycles) and Graph~B (1,050 nodes across 10 disjoint 105-cycles, ensuring 101 unique nodes per 100-hop walk), using 9,300 atomic edges across 6 templates from A and B (41.2\% Graph~B atomic rows) plus 6,000 Graph~A $H \in \{2, 3\}$ chains.
  \item \textbf{Filtered Wikipedia (2,187 chains, 6,561 items, 2,722 WikiText-2 chunks).} Each model-known chain contributes its two-hop query plus its constituent hop-1 and hop-2 facts ($3 \times 2{,}187 = 6{,}561$). Trained 3 epochs, effective batch 64, $M = 6$, $\lambda_{\mathrm{aux}} = 0.5$, peak LR $2.0 \times 10^{-5}$ on Ouro-1.4B.
  \item \textbf{Low-data Greek (60 two-hop + atomic).} Ouro-1.4B, peak LR $3.0 \times 10^{-5}$, 5 epochs, effective batch 32, $M = 10$, $\lambda_{\mathrm{aux}} = 0.5$, 6\% warmup.
  \item \textbf{GSM8K and CRUXEval (7,473 math train and 600 Python train / 200 test).} Single-phase GSM8K uses Ouro-1.4B, peak LR $2.0 \times 10^{-5}$, 3 epochs, batch 64, $M = 16$, $\lambda_{\mathrm{aux}} = 0.5$. Two-phase CRUXEval uses batch 32, $\lambda_{\mathrm{aux}} = 0.5$, and $2 \times 12$ slots with 4 parallel plus 2 rollout epochs on Ouro-1.4B (4 plus 1 rollout epochs and $2 \times 10$ slots under mutated-variable filtering) and 4 parallel plus 1 rollout epoch on Ouro-2.6B.
\end{itemize}
All runs were executed on single NVIDIA V100S-32GB, L4, L40S, H100-80GB, or H200-141GB GPUs under PyTorch 2.5--2.12 with \texttt{transformers} 4.57.6 for Ouro and Huginn and 5.27.1 for Dory1.0-4B. Except for Ouro-1.4B multi-seed verification (seeds 42, 123, 777), benchmark variants ran at fixed seed 42 with fixed-epoch checkpoints and no validation early stopping. Reproduction code is hosted at \url{https://github.com/simeronAI/marlin}.

\end{document}